# Center-Based Predictive Information for Pruning and Explainability of Mamba-Based EEG Classifiers: A Case Study on Depression Detection

Zeinab Shahsafdari [a], Mohsen SadatShahabi [b], Ahmad Kalhor [a], and Ahmad Shalbaf [b*]

***Abstract—*** Electroencephalography (EEG) is a promising, low-cost tool for screening major depressive disorder (MDD). Its clinical use, however, requires models that are accurate, compact, and interpretable. Mamba-based EEG classifiers are efficient, yet they are rarely compressed with criteria that assess whether a layer separates the diagnostic classes. This study therefore aims to prune Mamba-based EEG classifiers for MDD detection while preserving performance and explanations. We introduce Center-Based Predictive Information (CBPI), a bounded, directional, training-free measure of how well a layer's representation predicts the target, and use it to guide layer-wise pruning of MambaVision-T and EEGMamba. CBPI-guided pruning is compared with magnitude-based and random pruning on two cohorts, Mumtaz (58 subjects) and TDBRAIN (345 subjects), and explained with Integrated Gradients. On MambaVision-T, pruning removed 76% and 65% of the parameters on Mumtaz and TDBRAIN, accelerating inference by $2.1\times$ and $1.55\times$, while subject-level AUC was preserved or higher. EEGMamba was already compact, so it lost only 8% and 24% of its parameters, with essentially unchanged performance. At approximately matched parameter budgets, CBPI gave the highest accuracy on Mumtaz, whereas its advantage on TDBRAIN depended on the backbone. Furthermore, Integrated Gradients topographies of the pruned EEGMamba remained nearly identical to the unpruned model (Pearson $r \geq 0.993$) and retained a posterior MDD-related pattern, although this agreement serves as a consistency check rather than independent validation. These findings indicate that CBPI offers a simple route to compressing Mamba-based EEG classifiers with little loss, supporting efficient and interpretable depression screening.

## I. INTRODUCTION

MAJOR Depressive Disorder (MDD) remains one of the most prevalent and disabling mental illnesses across the globe [1]. Diagnosis usually depends on interviews and self-report questionnaires, which can be inconsistent and delay early intervention [2], [3]. This has motivated growing interest in Electroencephalography (EEG) as an objective, low-cost, and non-invasive candidate biomarker for MDD, owing to its ability to capture connectivity patterns associated with depression [1]. A substantial body of work has since coupled EEG with machine learning and deep learning pipelines to automate the detection of MDD, showing encouraging discriminative performance across a range of shallow and deep architectures [2], [4]. However, recent studies converge on two persistent limitations: first, that model interpretability is rarely addressed with the rigor needed for clinical trust, and second, that most reported architectures are not evaluated with deployment efficiency in mind [2], [3].

Meanwhile, the backbones used for sequence classification have shifted from convolutional and recurrent networks to Transformers [3], [5], [6], which capture long-range temporal dependencies in physiological signals but incur quadratic computational and memory costs in sequence length. This is particularly limiting for EEG, where recordings are long, multichannel, and heterogeneous in duration and montage across datasets. Structured State-Space Models, and Mamba in particular, address this trade-off by replacing self-attention with a selective, input-dependent recurrence that scales linearly with sequence length [5]. This has produced Mamba-based EEG backbones, most notably EEGMamba [7], which processes raw multichannel EEG as a 1D sequence through a bidirectional Mamba block with a spatio-temporal adaptive front end. In vision, MambaVision combines Mamba layers with self-attention in a hierarchical hybrid backbone with a favorable accuracy-throughput trade-off [8], making it a natural candidate for EEG transformed into 2D pseudo-images.

Despite their favorable asymptotic complexity, Mamba-based models still have substantial parameter counts. Recent compression efforts target large language models rather than biomedical classifiers, and methods such as Mamba-Shedder, SparseSSM, and gradient-aware unstructured pruning rank channels or blocks by weight magnitude or activation statistics, which are agnostic to whether a layer helps separate the diagnostic classes [9]–[11]. Class-discriminative criteria, including discrimination-aware channel selection, LDA-based neuron pruning, and complementary separability clustering, preserve task-relevant representations better than magnitude-based criteria, but almost exclusively in convolutional vision networks [12]–[15], where mainstream criteria remain magnitude- or similarity-based [16]. Quantifying what a layer encodes about the target is usually done with mutual information (MI) [17], which is symmetric, not expressed on a fixed scale (its upper bound depends on the label entropy), and hard to estimate for high-dimensional continuous features [18], [19], or with linear probes [20], whose training confounds the measurement. A bounded, directional, training-free measure of layer-wise predictive information is therefore needed to guide pruning of Mamba-based EEG backbones, where efficiency and diagnostic fidelity are both paramount.

[a] School of Electrical and Computer Engineering, College of Engineering, University of Tehran, Tehran, Iran

[b] Department of Biomedical Engineering and Medical Physics, School of Medicine, Shahid Beheshti University of Medical Sciences, Tehran, Iran

[*] Corresponding Author E-mail Address: shalbaf@sbmu.ac.ir (Dr Ahmad Shalbaf)

Explainability is equally important for clinical deployment. Deep EEG classifiers are often treated as black boxes, which limits clinician trust even when accuracy is high [3]. Post-hoc attribution methods such as Integrated Gradients trace decisions back to input channels and time points [21], [22], and objective evaluation of attribution quality is a recognized requirement [23]. What remains unaddressed is whether a heavily pruned model still relies on the brain regions consistently linked to depression, or whether compression silently degrades its reliance on clinically meaningful signal.

This paper addresses these gaps by introducing Center-Based Predictive Information (CBPI), a bounded, directional measure of the information a layer carries about the target, computed from the geometry between samples and class centers. For hard labels, CBPI reduces to the Center-Based Separation Index (CSI) [24], which we use for layer-wise pruning of Mamba-based classifiers. We evaluate it jointly for efficiency and neuro-scientific plausibility across two backbone families, two datasets, and an explainability audit. Our contributions are:

- CBPI and its use for pruning Mamba models. We formulate CBPI as a bounded, directional, training-free measure of how well a layer’s representation predicts a (possibly probabilistic) target through sample-to-class-center geometry, and show that it reduces to CSI [24] for hard labels (Proposition 1). Our experiments evaluate this hard-label case.
- A comparative study across 2D spatial and 1D sequence backbones. We apply CSI-guided pruning to MambaVision on pseudo-image EEG and to EEGMamba on raw 1D EEG, to test whether separability-driven pruning generalizes across input modalities.
- Validation on a small benchmark and a large clinical cohort. We evaluate unpruned and CSI-pruned models on the Mumtaz dataset [25] and on TDBRAIN, a large clinical EEG archive with a substantial MDD cohort [26].
- An explanation-consistency check. For EEGMamba, Integrated Gradients topographies of the pruned and unpruned models remain highly similar and retain a posterior MDD-related attribution pattern. Because attribution agreement was partly encouraged during pruning, this is a consistency check, not independent evidence that CSI preserves clinically relevant features.

## II. Materials and Preprocessing

### *A. Dataset Setup*

Two public datasets were used in this study. The first dataset released by Mumtaz et al. [25] includes resting state EEG recording for 58 subjects (36 men and 22 women) aged 18–65 years (mean ± SD: 39.3 ± 14.3 years). All participants were subjected to a clinical assessment by a psychiatrist based on DSM-IV criteria which resulted in 30 MDD patients and 28 Healthy subjects. The informed consent was obtained from all participants and the ethics committee of the Hospital University Sains Malaysia (HUSM), Kelantan, Malaysia approved the experiment. EEG data were collected using a 19-channel BrainMaster Discovery EEG cap using the international 10–20 electrode positioning standard. Recordings were taken for 5 minutes in resting-state condition with eyes closed (EC) at a sampling rate of 256 Hz, referenced to the linked-ear. The second dataset was TDBRAIN (Two Decades-Brainclinics Research Archive for Insights in Neurophysiology) [26] version 3.1 which includes 1274 subjects with formal status of healthy or various psychiatric disorders. Among these subjects, 345 subjects (187 men and 158 women) aged 18-82 years (mean ± SD: 42.7 ± 15.8 years) with healthy or MDD formal status (formal_status entry from TDBRAIN dataset) and usable resting state EEG recording in EC condition were utilized for the present study. Subjects with missing values were removed and not included. The formal status of the subjects was assessed based on DSM-5 criteria in a clinical interview. The EEG data were recorded using 26 EEG electrodes using 10-10 electrode placement standard for about 2 minutes with 500 Hz sampling frequency. All participants signed informed consent.

### *B. Preprocessing*

The EEG data for both datasets was processed using the MNE Python package version 1.12.1. The extra non-EEG channels were removed and signals were re-referenced to the average reference. Then the signals resampled to 200Hz to reduce computational burden and adopt to the model input dimensions. To remove power-line noise and slow drifts in the signal, a 0.5–40 Hz bandpass FIR filter was applied. Finally, all channels of a patient separately Z-scored to standardize different channels. To prepare signal as model input, signals from each subject, were segmented to 5 seconds windows with 50 percent overlap.

## III. Methodology

This section first introduces the two Mamba-based models used in the experiments, followed by the definition of the CBPI and its mathematical formulation. Next, the selected explainability method is described in detail. Finally, the proposed pipeline is presented, detailing the integration of the models, CBPI pruning, and the explainability method.

### *A. Model Architectures*

MambaVision-Tiny (MambaVision-T) [8] is a hybrid vision backbone developed by NVIDIA that combines convolutional feature extraction, selective state-space modeling, and self-attention in a four-stage hierarchical architecture. The input 2D pseudo-images (3×224×224) pass through a two-layer convolutional stem (40 and 80 channels), reducing spatial resolution by a factor of four. The first two stages use residual convolutional blocks to efficiently capture local patterns, with depths of 1 and 3 and embedding dimensions of 80 and 160. The final two stages operate at lower resolutions, with dimensions of 320 and 640 and depths of 8 and 4. These stages combine MambaVision Mixer blocks, which use gated, non-causal selective scans to model spatial dependencies, with Transformer self-attention to capture long-range relationships. The network's 16 blocks are followed by layer normalization, global average pooling, and a linear classifier. By restricting attention to the final stages, MambaVision-T maintains near-linear computational scaling through most of the network.

EEGMamba [7] is a state-space model built for end-to-end classification and representation learning from multichannel, non-stationary EEG signals. It handles varying channel counts and signal lengths. The input tensor has the shape [Batch, Channels, Segments, Points] which goes through spatio-temporal patching, linear projection to dimension D, and positional and channel embedding. The tokens that result from this process are fed into 12 bidirectional Mamba (BiMamba) layers. Each of these layers merges forward and backward state-space branches. These layers also use depthwise 1D convolutions, with a kernel size of four, SiLU activations, gated fusion, residual connections, and normalization. The bidirectional processing captures both past and future context, while keeping a linear computational complexity. A task-aware mixture-of-experts layer supports adaptation across heterogeneous EEG tasks. The output projection produces contextualized representations of shape [Batch, Channels, Segments, D]. During downstream fine-tuning, this projection is replaced by an identity mapping. Finally, a classification head takes over. It uses rearrangement, linear layers, ELU activation and dropout to produce the output logits.

## *B. Center-based Predictive Information (CBPI)*

Knowing what an intermediate layer of a deep network actually encodes about the target is essential for designing, comparing, and compressing models. The natural information-theoretic quantity for this is the mutual information (MI) between a layer’s representation and the target, as used in [17]. In practice, however, MI has two key limitations for this purpose. First, it is not on a fixed, interpretable scale: for discrete labels it is bounded by H(Y) ≤ log n_c, but this bound depends on the label distribution, so a raw value is hard to judge. Normalized variants such as I(Z;Y)/H(Y) exist, but they remain symmetric and do not reflect any specific prediction criterion. Second, it is not tied to any particular notion of predictability. It is symmetric, and it measures the KL divergence between the joint distribution and the product of the marginals, i.e., how far the two variables are from independence, regardless of how that dependence can be exploited. It is also invariant to any invertible transformation of the layer output, so it cannot tell whether the target distribution can be predicted from the layer's output through a given, practically useful criterion, such as class centers or a linear classifier. Moreover, MI is notoriously hard to estimate for continuous, high-dimensional layer outputs. Trained linear probes are practical, but they add a parametric model whose own optimization confounds the measurement. What is missing is a measure of how predictable the target is from a layer’s representation that is directional, bounded, and computable directly from samples.

We therefore introduce Center-Based Predictive Information (CBPI) as a general concept: the predictive information that a representation carries about a target distribution, measured through the geometry between samples and the class centers in the representation space. CBPI addresses the two limitations of MI noted above: it is directional (representation to target) and measures how predictable the target is from the layer, rather than how far the joint distribution departs from independence, and it lies on a fixed [0,1] scale. It is also estimated from samples without density estimation or training, so layers can be compared on their predictive information about the target. For classification, CBPI takes the form of the Center-based Separation Index (CSI) [24]: CSI is CBPI for certain (hard) labels, and the same construction extends to probabilistic labels through probability-weighted class centers, as is common for expert-annotated or clinical data where labels are uncertain or disputed (Proposition 1).

**CBPI for classification with hard labels: CSI.** Let $\{(x_i, \ell_i)\}_{i=1}^{m}$ be a labeled dataset, where $x_i \in \mathbb{R}^d$ and $\ell_i \in \{1, \ldots, n_c\}$ ($n_c = 2$ in this study). Let $X^l = \{x_i^l\}$ be the feature maps at layer $l \in \{1, \ldots, L\}$, with $X^0 = X$ and $x_i^l \in \mathbb{R}^{d_l}$. Features are normalized per dimension before distances are computed. Let $m_c = \sum_i \delta(\ell_i, c)$, where $\delta$ is the Kronecker delta. The class centroid, the sample-to-centroid distances, and the nearest-centroid assignment at layer $l$ are:

$$\mu_c^l = \frac{1}{m_c} \sum_{i=1}^{m} \delta(\ell_i, c)\, x_i^l \tag{1}$$

$$d_{ic}^l = \left\| x_i^l - \mu_c^l \right\|_2 \tag{2}$$

$$\hat{c}_i^l = \underset{c}{\operatorname{argmin}}\; d_{ic}^l \tag{3}$$

$$\mathrm{CSI}^l = \frac{1}{m} \sum_{i=1}^{m} \delta\left(\ell_i, \hat{c}_i^l\right) \in [0,1] \tag{4}$$

$\mathrm{CSI}^l$ is the fraction of samples whose nearest centroid is the centroid of their own class (for example, 0.8 means that 80% of the samples are closest to their own class center). It needs no trained classifier, and it works best when each class is roughly unimodal around a focal point.

**CBPI with probabilistic labels.** Suppose each sample carries a label distribution $p_i = \left(p_{i1}, \ldots, p_{in_c}\right)$, with $p_{ic} \geq 0$ and $\sum_c p_{ic} = 1$, for example an expert-assigned membership probability. Each sample contributes to every class center in proportion to its membership probability:

$$\mu_c^l = \frac{\sum_{i=1}^{m} p_{ic}\, x_i^l}{\sum_{i=1}^{m} p_{ic}} \tag{5}$$

With $d_{ic}^l = \| x_i^l - \mu_c^l \|_2$ as in (2), the distances are mapped to a distribution over classes by a softmax with temperature $T > 0$:

$$q_{ic}^{l} = \frac{\exp\left(-\left(d_{ic}^{l}\right)^2/T\right)}{\sum_{k=1}^{n_c}\exp\left(-\left(d_{ik}^{l}\right)^2/T\right)} \quad (6)$$

CBPI measures the agreement between the given label distribution and the center-based prediction:

$$\mathrm{CBPI}^{l} = \frac{1}{m}\sum_{i=1}^{m}\sum_{c=1}^{n_c}\min\left(p_{ic}, q_{ic}^{l}\right)$$

$$= 1 - \frac{1}{m}\sum_{i=1}^{m}\frac{1}{2}\left\|p_i - q_i^{l}\right\|_1 \in [0,1] \quad (7)$$

$\mathrm{CBPI}^{l} = 1$ only if $q_i^{l} = p_i$ for every sample, that is, complete predictability under the center-based criterion. The score is directional: it quantifies how well the geometry of layer $l$ predicts the label distribution. In plain words, the softmax in (6) turns “closer to a class center” into “more probable”, with T controlling how sharp this is (a small T approaches the nearest-center rule, a large T flattens the probabilities), and (7) averages over samples how much the predicted distribution overlaps with the given labels: 1 for identical, 0 for disjoint. Because squared distances grow with the dimensionality of the layer, T should be scaled with it (e.g., by dividing the squared distances by the layer width) so that layers of different widths are compared at a comparable sharpness.

**Proposition 1 (CSI as the hard-label form of CBPI).** If $p_i = e_{\ell_i}$ (one-hot), then (5) reduces to (1), and (7) reduces to $\mathrm{CBPI}^{l} = \frac{1}{m}\sum_i q_{i,\ell_i}^{l}$. As $T \to 0$, $q_i^{l}$ becomes one-hot at the nearest center (assuming no ties), so $\mathrm{CBPI}^{l} \to \mathrm{CSI}^{l}$ of (4). CSI is therefore CBPI with hard labels and hard assignment, and the probabilistic form is the general concept that extends the center-based formulation to uncertain labels.

**Interpretation of the scale.** With hard labels, chance level is about $1/n_c$, not 0, so a chance-corrected value $(\mathrm{CSI}^{l} - 1/n_c)/(1 - 1/n_c)$ may be reported (clip at 0 if negative). This chance level holds only for balanced classes; with imbalanced classes, report balanced accuracy (mean per-class recall) instead. With soft labels, the chance level depends on the $p_i$ and on $T$. CBPI should therefore be compared across layers of the same model and data, with the same (width-normalized) $T$.

**Relation to mutual information.** CBPI and MI answer different questions. MI is symmetric and measures how far the joint distribution of a layer’s representation and the target departs from independence. Its raw value is bounded by $I(Z;Y) \leq H(Y) \leq \log n_c$, a limit that depends on the label distribution, so a given value is hard to interpret. MI therefore does not provide a measure of predictability under a specific, interpretable criterion. CBPI is directional and prediction-oriented, lies on a fixed $[0,1]$ scale, and is computed directly from sample geometry without density estimation. CBPI therefore offers a way to compare the predictive information of different layers, and it complements MI rather than replacing it.

**Hard-label case used in this study.** Below, labels are hard ($n_c = 2$), so CBPI is computed as CSI.

*Linear-classifier view.* For two classes, $\| x - \mu_1^{l} \|_2^2 > \| x - \mu_2^{l} \|_2^2$ is equivalent to $2x^\top(\mu_2^{l} - \mu_1^{l}) > \| \mu_2^{l} \|_2^2 - \| \mu_1^{l} \|_2^2$. Hence $\hat{c}(x) = 2 \Leftrightarrow w_l^\top x + b_l > 0$, with

$$w_l = \mu_2^{l} - \mu_1^{l}, \quad b_l = -\frac{1}{2}\left(\left\|\mu_2^{l}\right\|_2^2 - \left\|\mu_1^{l}\right\|_2^2\right) \quad (8)$$

$\mathrm{CSI}^{l}$ is thus the accuracy of a fixed, training-free linear classifier whose hyperplane is the perpendicular bisector of the segment joining the two centroids. $\mathrm{CSI}^{l} = 1$ implies that the layer’s features are linearly separable. A low CSI does not imply inseparability, only that this particular hyperplane fails to separate the classes. Since CSI is plain accuracy, class imbalance can inflate it, so per-class or balanced CSI is advisable.

*CSI-based pruning.* $\mathrm{CSI}^{l}$ is a proportion estimated from $m$ samples, with standard error:

$$\mathrm{SE}(\mathrm{CSI}^{l}) = \sqrt{\frac{\mathrm{CSI}^{l}(1-\mathrm{CSI}^{l})}{m}} \quad (9)$$

Differences between blocks smaller than about 2·SE should not be interpreted as real; because windows from the same subject are correlated, this value is optimistic, so we also report fold-wise SDs. Computing CSI after each block gives a layer-wise separability profile. Blocks that follow the point where the profile saturates add little class separation and are candidates for removal. Only trailing blocks are pruned, and the cutoff is confirmed on validation performance (Section III.D). To avoid optimistic estimates, centroids are computed on training data and CSI is evaluated on held-out data, which is also what Eq. (9) assumes. This allows a network to be profiled layer by layer, so that weak and effective layers can be located and candidate networks ranked by layer-wise separability.

**Regression counterpart.** For regression, where targets are continuous, class separation does not apply. CBPI as defined here addresses classification. For regression targets, a counterpart based on target smoothness, the Smoothness Index (SmI), has been proposed. It is defined per sample as:

$$\mathrm{smi}_i = \frac{d_i^{\max} - d_i^{*}}{d_i^{\max} - d_i^{\min}}, \qquad d_i^{*} = \|y_i - y_{i^*}\|, \quad (10)$$

where $i^*$ is the nearest neighbor of $x_i$ in the input space, $d_i^{\max} = \max_q \| y_i - y_q \|$, and $d_i^{\min} = \min_{q \neq i} \| y_i - y_q \|$. SmI averages $\mathrm{smi}_i$ over samples and measures how much nearby inputs lead to nearby targets. Thus, each sample scores 1 when its nearest input neighbor also has the closest target, and 0 when that neighbor’s target is the farthest one. If all target distances for a sample are equal ($d^{max} = d^{min}$), its score is set to 1 by convention. We do not use it here.

## *C. Explainability (XAI)*

Integrated Gradients (IG) is a gradient-based attribution method that helps explain how a model makes predictions by accumulating the gradients of the output with respect to the input along a straight-line path from a reference baseline to the actual input [21]. This method is based on two ideas. One is sensitivity, which means a feature that changes the output receives non-zero attribution. The other is implementation invariance, which means functionally equivalent networks give identical attributions [21]. It also meets completeness, so the attributions sum to the difference between the model output at the input and at the baseline [21]. These features distinguish IG from vanilla gradient saliency [27], which suffers from gradient saturation, and from DeepLIFT and LRP, which depend on architecture-specific propagation rules and can violate implementation invariance [21], [28]. IG requires only differentiability, so it applies directly to selective state-space models such as Mamba, where attention-based explanations are not available by default and must be approximated through reformulations [29]. Compared to perturbation-based approaches such as LIME [30] and SHAP [31], IG is computationally efficient, since it needs only a small number of gradient evaluations rather than many perturbed forward passes, and its attributions are deterministic and not subject to sampling variance. When the resulting channel-wise attributions are projected onto the scalp as topographic maps, they become spatially interpretable: the model’s decision evidence can be linked to cortical regions and compared with established neurophysiological findings in depression, which supports transparency in clinical AI [32], [33].

IG also has limitations. Its attributions depend on the choice of baseline, and an uninformative baseline (e.g., all-zeros) may itself carry meaning for the model, so different baselines can produce different explanations [34]. Because the integral is approximated numerically, the result depends on the number of interpolation steps, and the straight-line path may pass through off-manifold inputs that the model never saw during training. Like other gradient-based methods, IG can produce noisy attributions and is not guaranteed to reflect faithful model behavior unless validated, for example with randomization or deletion tests [35], [36]. Attributions reflect the model’s learned dependence, not causal neural mechanisms, so they should not be read as physiological ground truth. The topographic projection adds its own constraints: scalp maps are interpolated from a limited number of electrodes, so spatial resolution is coarse, particularly with low-density montages such as the 19-channel 10-20 system, and volume conduction blurs the link between scalp attributions and the underlying cortical sources [37]. Compared with perturbation-based methods, IG captures only first-order, local sensitivity along the path and does not model feature interactions explicitly.

## *D. Main Pipeline and Experimental Setup*

Fig. 1 shows the high-level pipeline. Each EEG recording is turned into two input representations: a 2D pseudo-image for MambaVision and a 1D patched signal sequence for EEGMamba. Both representations are fed into a fine-tuned, unpruned Mamba backbone and then Integrated Gradients (IG) is applied to each backbone. We then prune each backbone with the Center-based Separation Index and fine-tune the pruned model. IG is applied again to the pruned model, so the explanations before and after pruning can be compared. We used the same pipeline for the 19-channel and 26-channel datasets. Only the number of input channels and the electrode list used for the topographic maps differ.

For each subject, we concatenated all recording segments along time and set the channel count to the dataset’s montage (19 or 26 channels). The signal was sampled at 200 Hz and cut into 5 seconds windows with 50 percent overlap. Each window inherited its subject’s label (healthy control, HC, or major depressive disorder, MDD). Training windows were augmented with a random time shift of up to $\pm 40$ samples, channel dropout ($p=0.08$), per-channel amplitude jitter ($\sigma=0.04$) and additive Gaussian noise (1.5% of the mean absolute amplitude). Each of the shift, jitter and noise steps was applied with probability 0.75. Mixup ($\alpha=0.15$) was applied at the batch level.

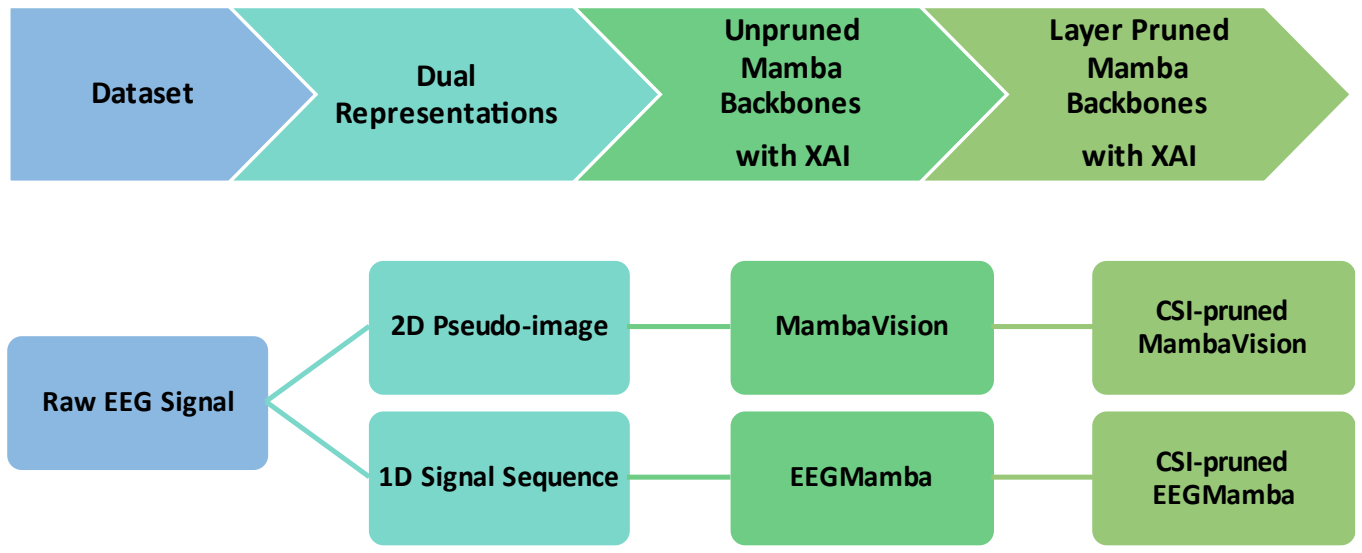

**Fig. 1.** High-level pipeline diagram.

To accommodate the input requirements of the two Mamba backbones, the initial 5-second EEG windows were adapted to model-specific input representations. For MambaVision, the window duration was reduced to 3 seconds (channels $\times$ 600 samples at 200 Hz). Each window was then divided into three consecutive 1-second segments, with each segment forming one color channel of a pseudo-image and the rows representing the electrodes. Each of the three segments was bilinearly resized to $224 \times 224$ pixels and min–max normalized to the range [0,1]. Finally, the resulting image was standardized using the ImageNet mean and standard deviation so that it matches the statistics expected by the pretrained vision backbone. This representation lets a vision model apply its pretrained filters to EEG data, and the row-per-electrode layout helps us trace attributions back to each electrode. For EEGMamba, we used a 5-second window of raw signal and divided it into five non-overlapping 1-second patches of 200 samples per channel. This produced an input tensor with dimensions channels$\times 5 \times 200$, preserving the electrode layout and temporal order without converting the data into an image. Thus, the two views show the recording to the models in complementary ways: one as a 2D texture-like pattern for MambaVision, the other as a sequence of patches for EEGMamba.

Both backbones are built on selective state-space (Mamba) models, which model long sequences with linear complexity. For the image branch, we used the ImageNet-1K-pretrained MambaVision-T backbone, a hybrid Mamba–Transformer architecture that combines Mamba-based mixer blocks with self-attention blocks in its later stages. We replaced its original classifier with a task-specific head of Linear (512) – ReLU – Dropout (0.35) – Linear (2) and fine-tuned the whole network. For the signal branch, we used EEGMamba, a Mamba-based model of 12 layers with an embedding size of 200 and a feed-forward size of 800, initialized from its pretrained weights. We removed the reconstruction head used during pretraining and average-pooled the patch representations over electrodes and patches. The pooled vector was passed to the same Linear(512)–ReLU–Dropout(0.35)–Linear(2) classification head. The two backbones differ in input type, pretraining domain (natural images versus EEG) and depth, but they share the classification head, loss, optimizer and training protocol. Although both backbones were fine-tuned using a consistent downstream optimization protocol and classification head, they differ in their pretraining domains, architectural designs, and input representations. Therefore, the observed performance differences should be interpreted as comparisons between complete modeling pipelines rather than as isolated effects of backbone architecture.

We used subject-wise stratified group 5-fold cross-validation, so no subject appears in more than one split. A further subject-wise split of each training portion served as the validation set. Models were trained with AdamW (lr=1e-5, weight decay=1e-4, no decay on biases and normalization parameters) and focal loss ($\alpha=0.5$, $\gamma=2.5$). We used mixed precision, a learning-rate reduction of ×0.2 on validation-loss plateaus, and early stopping (patience 10, at most 30 epochs). Window-level probabilities were averaged per subject to give a subject-level prediction. The decision threshold was chosen once by Youden’s J on pooled validation subjects and applied to all test folds. Performance was assessed with standard binary-classification metrics (accuracy, AUC, sensitivity and specificity), computed at the subject level and the window level. To quantify the uncertainty of model performance, 95% confidence intervals were estimated using 2,000 subject-level bootstrap resamples for all four model–dataset combinations. Resampling was performed separately within each test fold, and percentile-based confidence intervals were calculated for accuracy, balanced accuracy, and AUC. These results are omitted to save space.

After training, IG was computed with Captum for the held-out test subjects of each fold, so every explanation comes from a model that never saw that subject. We used 50 interpolation steps, an all-zero baseline in the model’s normalized input space, and the subject’s true class as the target. We checked the convergence delta for each batch. For each subject we used up to 10 randomly chosen windows. For MambaVision, attributions were averaged over the image rows belonging to each electrode and over the three-color channels. For EEGMamba, they were averaged over patches and time samples. This gave one attribution value per electrode, averaged over windows. These values were projected onto the scalp with MNE on the standard 10–20 montage. We then averaged them within HC and MDD and computed an MDD − HC difference map.

For each prunable block (MambaVision stage blocks, or EEGMamba layers) we took the block’s output on the validation set and averaged it over its spatial or token dimension. We then computed the CSI. The CSI assigns each sample to the nearest class centroid (Euclidean distance) and measures the fraction assigned to its true class. CSI was averaged over folds. We keep all blocks up to the last one whose CSI is within a tolerance $\varepsilon$ of the profile peak and prune the rest: $\varepsilon = 0$ for MambaVision-T (the last block that sets a new CSI maximum) and $\varepsilon = 5\%$ of the peak for EEGMamba, with at least two layers pruned. We scanned the cutoff depth and its two neighbours with a reduced 3-fold run. The deepest cut that satisfied three conditions was chosen:

- accuracy within 0.003 of the shallowest candidates;
- a CSI increase of less than 0.02 from the last kept block to the removed blocks;
- preservation of the MDD attribution map relative to the unpruned model.

The attribution checks used Pearson correlation and cosine similarity; for EEGMamba it also required top-5 electrode overlap (Jaccard). Pruned blocks were replaced with identity mappings. The pruned model was warm-started from the corresponding unpruned fold model. All retained blocks were frozen except the two adjacent to the cut. Training used lr/3 and two auxiliary losses against the frozen unpruned model as teacher. The first aligned pooled features by cosine distance ($\lambda=0.5$). The second aligned the class-conditional (MDD) input-gradient saliency by cosine distance. We compared CSI pruning with magnitude-based and random pruning (5 seeds) at the approximately same parameter budget. We profiled parameters, FLOPs, latency and throughput. We reported the IG analysis for EEGMamba, whose input preserves the electrode layout and temporal order; the MambaVision-T pseudo-images are not analyzed here. The results are reported in the following section.

# IV. Results

## *A. Main Results*

Tables I and II report how CSI-based layer pruning affects efficiency and diagnostic performance on both datasets. All metrics are means over the five subject-wise test folds. Subject-level metrics average window probabilities per subject and use one global decision threshold. Image-level metrics (window-level for EEGMamba) are computed over all test windows.

TABLE I
Efficiency before and after CSI pruning

| Model | Variant (pruned blocks) | Params (M) | FLOPs (B) | Lat (ms) | Through-put (/s) |
| --- | --- | --- | --- | --- | --- |
| **Mumtaz Dataset** | | | | | |
| **Mamba-Vision-T** | Unpruned | 31.5 | 9.1 | 2.74 | 364.8 |
| | CSI-pruned (9/16) | 7.39 | 4.82 | 1.32 | 756.6 |
| **EEG-Mamba** | Unpruned | 3.38 | 1.69 | 6.19 | 161.7 |
| | CSI-pruned (2/12) | 3.11 | 1.55 | 5.81 | 172.2 |
| **TDBRAIN Dataset** | | | | | |
| **Mamba-Vision-T** | Unpruned | 31.5 | 9.1 | 2.78 | 359.5 |
| | CSI-pruned (7/16) | 10.9 | 6.3 | 1.79 | 557.8 |
| **EEG-Mamba** | Unpruned | 3.38 | 2.3 | 6.30 | 158.7 |
| | CSI-pruned (7/12) | 2.57 | 1.7 | 4.73 | 211.5 |

CSI pruning produced substantial savings for MambaVision backbones. On the Mumtaz cohort, the CSI profile identified the last 9 of 16 MambaVision-T blocks as redundant. Removing them cut parameters from ~31M to ~7M (−76%) and FLOPs from ~9B to ~4B. Latency fell from 2.74 ms to 1.32 ms, a 2.1× throughput gain. On TDBRAIN, the cut was shallower: the last 7 blocks of MambaVision-T. Parameters fell by 65%, and throughput rose by 1.55×.

EEGMamba is already compact (3.38M parameters), so its savings were smaller: −8% parameters and 1.07× throughput on Mumtaz, and −24% parameters, −26% FLOPs and 1.33× throughput on TDBRAIN. On Mumtaz, the EEGMamba cutoff equals the minimum depth imposed by the selection rule (two layers), so its CSI profile gives little evidence of redundant blocks.

TABLE II
DIAGNOSTIC PERFORMANCE BEFORE AND AFTER CSI PRUNING (MEAN OVER FOLDS). SENS/SPEC. ARE WINDOW LEVEL.

| Model | Variant | Subj. Acc (±SD) | Subj. AUC | Img. Acc | Img. AUC | Sens. | Spec. |
|---|---|---|---|---|---|---|---|
| **Mumtaz Dataset** | | | | | | | |
| **Mamba Vision-T** | Un-pruned | 0.932 (±0.034) | 0.927 | 0.878 | 0.923 | 0.866 | 0.892 |
| | CSI-pruned | 0.915 (±0.053) | 0.954 | 0.867 | 0.936 | 0.837 | 0.902 |
| **EEG-Mamba** | Un-pruned | 0.896 (±0.065) | 0.970 | 0.900 | 0.951 | 0.924 | 0.873 |
| | CSI-pruned | 0.914 (±0.053) | 0.970 | 0.901 | 0.951 | 0.923 | 0.876 |
| **TDBRAIN Dataset** | | | | | | | |
| **Mamba Vision-T** | Un-pruned | 0.780 (±0.045) | 0.809 | 0.735 | 0.792 | 0.715 | 0.754 |
| | CSI-pruned | 0.739 (±0.036) | 0.818 | 0.757 | 0.802 | 0.672 | 0.836 |
| **EEG-Mamba** | Un-pruned | 0.858 (±0.027) | 0.912 | 0.854 | 0.900 | 0.807 | 0.897 |
| | CSI-pruned | 0.855 (±0.021) | 0.908 | 0.850 | 0.897 | 0.813 | 0.883 |

Diagnostic performance was largely preserved. On Mumtaz, MambaVision-T’s subject-level accuracy changed from 0.932 to 0.915 while its subject-level AUC rose from 0.927 to 0.954. EEGMamba improved from 0.896 to 0.914 with an unchanged AUC of 0.97. On TDBRAIN, EEGMamba lost 0.003 accuracy and 0.004 AUC. MambaVision-T showed the largest subject-level accuracy drop (0.780 to 0.739), yet its subject-level AUC (0.809 to 0.818) and image-level accuracy (0.735 to 0.757) both increased. This suggests the drop may come from the global threshold rather than from lost discriminative information. Every accuracy change is within about one-fold-wise standard deviation (0.02–0.07), so we describe the pruned models as comparable to, not better than, the originals. Across models, EEGMamba performed better on the larger and more heterogeneous TDBRAIN cohort (subject accuracy 0.855–0.858 against 0.739–0.780 for MambaVision-T). All models scored lower on TDBRAIN than on Mumtaz.

## *B. CSI Ablation for Adjacent Blocks*

We tested how sensitive CSI-based pruning is to the exact cutoff by comparing the selected cutoff with its two neighbouring cutoffs. To save space, we report this analysis only for MambaVision-T on the Mumtaz dataset. The remaining models and the TDBRAIN dataset followed the same procedure (candidate cutoffs, reduced 3-fold scan, and selection criteria) and are omitted here.

Fig. 2 shows the CSI of each of the 16 MambaVision-T blocks (mean ± SD over five folds). CSI is far above chance (0.5) at every block. It rises from 0.881 at the first block to 0.926 at the third block of stage 3 (level2_block2) and then stays flat: the remaining blocks reach 0.926–0.930, at most 0.004 higher, so they add little class separation. We evaluated three adjacent cutoffs (K = 9, 10 and 11 blocks pruned) in a reduced 3-fold run (15 epochs, early-stopping patience 5; Table III).

Each extra block pruned removed about 1.04M parameters and 0.41B FLOPs. Subject-level AUC was stable (0.951, 0.954 and 0.964), whereas subject-level accuracy was not monotonic (0.914, 0.775 and 0.897). We selected K = 9, as the deeper candidates did not satisfy the predefined selection criteria.

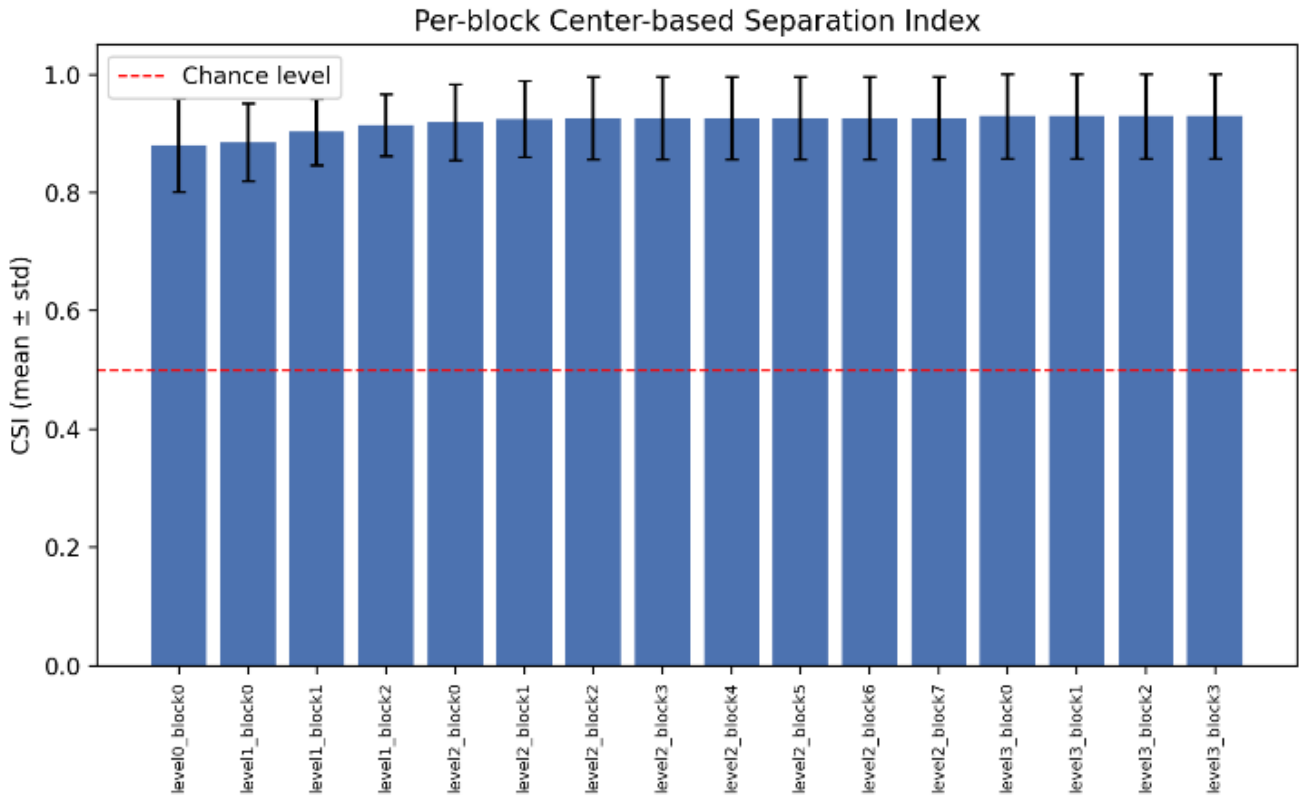

**Fig. 2.** Per-block Center-based Separation Index (mean ± SD over five folds) for MambaVision-T on the Mumtaz dataset. The dashed red line marks chance level (0.5). Blocks are ordered by depth: stage 1 (1 block), stage 2 (3), stage 3 (8) and stage 4 (4).

TABLE III
ADJACENT-CUTOFF COMPARISON FOR MAMBAVISION-T ON MUMTAZ REDUCED THREE-FOLD ANALYSIS

| Blocks pruned (k) | CSI of last retained block (±SD) | Params (M) | FLOPs (B) | Subj. acc | Subj. AUC |
|---|---|---|---|---|---|
| **9** | 0.9265 (±0.0699) | 7.39 | 4.82 | 0.914 | 0.951 |
| **10** | 0.9251 (±0.0644) | 6.35 | 4.41 | 0.775 | 0.954 |
| **11** | 0.9199 (±0.0642) | 5.31 | 4.01 | 0.897 | 0.964 |

## *C. Comparison with Other Pruning Methods*

To test whether the CSI criterion matters, we compared it with magnitude-based pruning (removing the blocks with the smallest parameter L2 norm) and random pruning (mean of 5 seeds). Both baselines removed blocks until their removed-parameter count approximately matched CSI’s, and the pruned models were fine-tuned with the same protocol (Table IV).

The advantage of CSI depends on the dataset and backbone. On Mumtaz, CSI gave the best subject- and image-level accuracy and AUC for MambaVision-T. Its subject-level accuracy was 3.3 points above magnitude pruning and 3.1 points above random pruning. EEGMamba showed the same ordering in subject-level accuracy (0.914 against 0.896 and 0.903). On TDBRAIN, CSI was clearly better than random pruning only for EEGMamba (0.855 against 0.829) and equal to magnitude pruning there. For MambaVision-T on TDBRAIN, CSI had the best image-level accuracy and AUC, but its subject-level accuracy was lower than both baselines. Random pruning was therefore a strong baseline for MambaVision-T on TDBRAIN, which is consistent with the depth redundancy of this backbone. Because the parameter budget is approximately matched but the FLOPs are not, CSI-pruned MambaVision-T kept more computation than the baselines (e.g., ~4B against ~1B FLOPs on Mumtaz). The baselines therefore run faster, and CSI’s benefit shows up as higher accuracy at the same size where it exists, not as speed. We make no significance claims, since no test was run and fold-wise SDs (0.02–0.07) exceed most gaps.

TABLE IV
ADJACENT-CUTOFF COMPARISON FOR MAMBAVISION-T ON MUMTAZ REDUCED THREE-FOLD ANALYSIS

| Model/ Method | Params (M) | FLOPs (B) | Lat. (ms) | Subj. Acc | Subj. AUC | Img. Acc | Img. AUC |
|---|---|---|---|---|---|---|---|
| **Mumtaz Dataset** | | | | | | | |
| **Mamba Vision-T/ Unpruned** | ~31.5 | ~9.1 | 2.74 | 0.932 | 0.927 | 0.878 | 0.923 |
| **CSI** | ~7 | ~4 | 1.32 | 0.915 | 0.954 | 0.867 | 0.936 |
| **Magnitude** | ~7 | ~1 | 0.35 | 0.882 | 0.949 | 0.827 | 0.917 |
| **Random** | ~7 | ~1 | 0.58 | 0.884 | 0.951 | 0.833 | 0.924 |
| **EEG-Mamba/ Unpruned** | 3.38 | 1.69 | 6.19 | 0.896 | 0.970 | 0.900 | 0.951 |
| **CSI** | 3.11 | 1.55 | 5.81 | 0.914 | 0.970 | 0.901 | 0.951 |
| **Magnitude** | 3.11 | 1.55 | 5.84 | 0.896 | 0.970 | 0.901 | 0.951 |
| **Random** | 3.11 | 1.55 | 5.90 | 0.903 | ~0.970 | 0.901 | 0.951 |
| **TDBRAIN Dataset** | | | | | | | |
| **Mamba Vision-T/ Unpruned** | ~31.5 | ~9.1 | 2.78 | 0.780 | 0.809 | 0.735 | 0.792 |
| **CSI** | ~10.9 | ~6.3 | 1.79 | 0.739 | 0.818 | 0.757 | 0.802 |
| **Magnitude** | ~12.6 | ~1.6 | 0.50 | 0.759 | 0.800 | 0.719 | 0.775 |
| **Random** | ~10.5 | ~3.3 | 1.17 | 0.754 | 0.798 | 0.740 | 0.781 |
| **EEG-Mamba/ Unpruned** | 3.38 | ~2.3 | 6.30 | 0.858 | 0.912 | 0.854 | 0.900 |
| **CSI** | 2.57 | ~1.7 | 4.73 | 0.855 | 0.908 | 0.850 | 0.897 |
| **Magnitude** | 2.57 | ~1.7 | 4.71 | 0.855 | 0.909 | 0.848 | 0.897 |
| **Random** | 2.57 | ~1.7 | 4.72 | 0.829 | 0.887 | 0.832 | 0.877 |

### *D. Explanation-preservation Results*

To test whether CSI pruning preserves the evidence the model uses and not only its accuracy, we compared Integrated Gradients (IG) attributions of the baseline and pruned EEGMamba on Mumtaz (HC $n=28$, MDD $n=30$; 19 channels) and TDBRAIN (HC $n=179$, MDD $n=166$; 26 channels). Attributions were computed toward each subject’s true class and averaged within each group to obtain HC and MDD maps and their difference (MDD−HC). We compared baseline and pruned maps using Pearson correlation, cosine similarity, the overlap of the top-5 channels (Jaccard index), regional mean attribution and frontal asymmetry (Tables V and VI, Fig. 3)

TABLE V
AGREEMENT BETWEEN BASELINE AND PRUNED EEGMAMBA ATTRIBUTIONS (HC/MDD/MDD-HC; JACCARD=TOP-5 CHANNEL OVERLAP

| Dataset | Pearson r | Cosine Similarity | Top-5 Jaccard |
|---|---|---|---|
| **Mumtaz** | 0.9997/0.9994/0.9996 | 0.9999/0.9997/0.9993 | 1.00 |
| **TDBRAIN** | 0.9936/0.9981/0.9958 | 0.9975/0.9978/0.9960 | 0.67 |

Baseline and pruned maps were nearly identical. Pearson r was at least 0.993 and cosine similarity at least 0.996 for the HC, MDD and MDD−HC maps on both datasets (Table V), and panels (a) and (b) of Fig. 3 look almost the same. Both datasets show the same main contrast: MDD attribution is higher over posterior (occipital) channels, and HC attribution is higher over frontal and central channels, although the extent of this HC pattern differs between the datasets. These similarity scores mostly reflect the large-scale pattern, so we also looked at channel rankings and at the pruning shift maps.

On Mumtaz, the top-5 channels were identical before and after pruning (Jaccard=1.00), and the shift maps were small (about $10^{-6}$, roughly 2% of the peak difference). Pruning slightly raised HC attribution (mostly right frontal and occipital) and slightly lowered MDD attribution across most of the scalp, which looks like a small rescaling rather than a change in important regions. On TDBRAIN, one of the top-channels changed (Jaccard=0.67), and shifts were about three to four times larger (up to $\sim 3\times10^{-6}$, roughly 6% of the peak difference). They also had structure: HC attribution rose at prefrontal channels and fell over the fronto-central midline and right occipital area, while MDD attribution rose over left frontal and occipital areas and fell at Fp1 (panels (c) and (d) of Fig. 3).

On Mumtaz, regional means changed by 3–4% (Table VI). The occipital value (−28%) and frontal asymmetry (−42%) changed more in relative terms, but both are tiny in absolute size (about $10^{-6}$, against peaks of about $4\times10^{-5}$), so we do not interpret them.

On TDBRAIN, regional means changed by 6–15%. The prefrontal difference became about 15% more negative and the occipital difference about 8% more positive, while the fronto-central, central and centro-parietal differences weakened by 6–10%. Pruning therefore sharpened the prefrontal-versus-occipital contrast slightly. Frontal asymmetry changed by only 3%.

TABLE VI
CHANGE IN REGIONAL ATTRIBUTION OF EEGMAMBA AFTER PRUNING (Δ% = (PRUNED − BASELINE) / |BASELINE|; REGIONAL MEANS OF THE MDD − HC MAP; MUMTAZ HAS NO FRONTO-CENTRAL OR CENTRO-PARIETAL REGIONS)

| Region | Mumtaz | TDBRAIN |
|---|---|---|
| **Prefrontal** | −2.9% | −14.6% |
| **Frontal** | −4.1% | n/a (baseline near 0) |
| **Fronto-central** | – | +7.6% |
| **Central** | −2.9% | +6.3% |
| **Centro-parietal** | – | +10.1% |
| **Parietal** | −4.2% | +10.3% |
| **Occipital** | −28.2%* | +8.2% |
| **Frontal asymmetry** | −41.8%* | −3.1% |

*Small absolute values (about $10^{-6}$); not interpreted.

CSI pruning largely preserved the explanations of EEGMamba. The posterior MDD pattern stayed stable across pruning and across both datasets. The HC pattern was frontal-to-central in both but differed in extent (broad on Mumtaz, focal over right central areas on TDBRAIN), so we do not treat its spatial layout as a general finding. These results describe what the models use, not brain physiology. They are based on group-averaged maps from 19 and 26 electrodes (interpolated), without significance tests or repeat runs. The posterior MDD pattern should be checked against spectral analyses, such as alpha power, before any physiological interpretation.

## V. DISCUSSION

This study asked whether a class-separability criterion can guide layer pruning of Mamba-based EEG classifiers without discarding the evidence they use. In MambaVision-T, CSI saturated early (0.926 by the third block of stage 3; later blocks within 0.004), and removing the later blocks cut 76% (Mumtaz) and 65% (TDBRAIN) of the parameters with accuracy within one-fold-wise SD and AUC stable or higher. EEGMamba is already compact, so savings were smaller (8–24%) at essentially unchanged performance; on Mumtaz its cutoff equaled the minimum depth imposed by the selection rule, so its profile gave little evidence of redundancy. Because plateau differences ($\leq 0.004$) are far below the fold-wise SD ($\approx 0.07$), CSI is best read as a low-cost screening signal for where separability saturates, not a precise block ranking; each cutoff was therefore confirmed by validation accuracy, AUC and attribution agreement. Since CSI is computed on an already fine-tuned model and the pruned network is fine-tuned again, the savings apply to inference.

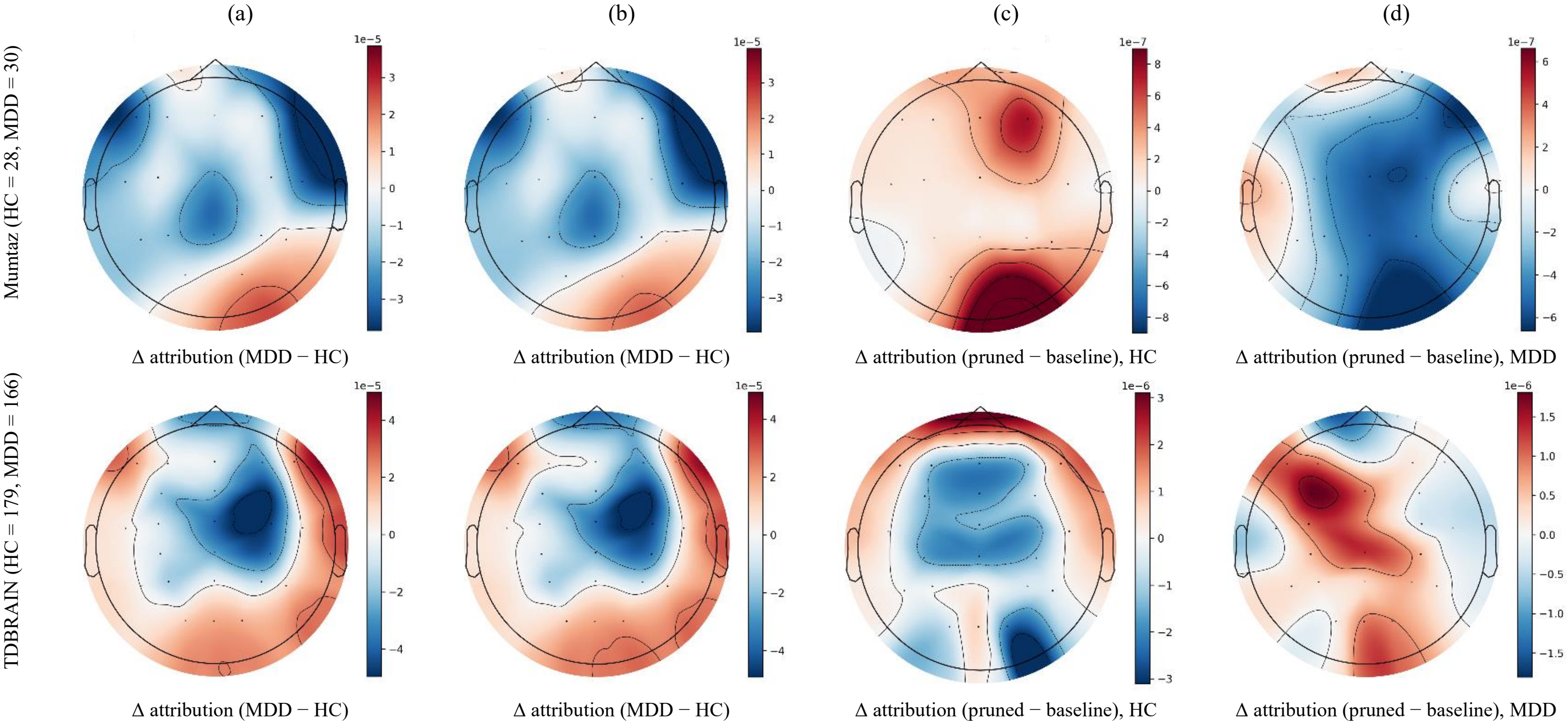

**Fig. 3.** CSI pruning preserves the group-level attribution topography of EEGMamba, with a larger redistribution on TDBRAIN than on Mumtaz. Group-averaged Integrated Gradients attributions (toward each subject’s true class) for Mumtaz (top; HC n=28, MDD n=30) and TDBRAIN (bottom; HC n=179, MDD n=166). (a) MDD − HC difference map of the baseline model. (b) The same map for the CSI-pruned model, on the same color scale as (a). (c, d) Pruning shift (pruned − baseline) for HC and MDD. Panels (c) and (d) use individual color scales (Mumtaz $\pm 8 \times 10^{-7}$ and $\pm 6 \times 10^{-7}$; TDBRAIN $\pm 3 \times 10^{-6}$ and $\pm 1.7 \times 10^{-6}$), so color intensity should not be compared across them. Baseline and pruned maps were highly correlated (Pearson $r \geq 0.993$; cosine similarity $\geq 0.996$), and the top-5 channel overlap (Jaccard) was 1.00 on Mumtaz and 0.67 on TDBRAIN. Dots mark electrode positions; colors beyond the electrode hull are interpolated.

The advantage of CSI over simple baselines was dataset- and backbone-dependent. It gave the highest accuracy on Mumtaz for both backbones, matched magnitude pruning and exceeded random pruning for EEGMamba on TDBRAIN, and was not consistently better for MambaVision-T on TDBRAIN, where random pruning was competitive, consistent with depth redundancy. At approximately matched parameters, CSI-pruned MambaVision-T kept more FLOPs than the baselines (≈4B vs ≈1B on Mumtaz), so its benefit is accuracy at a given size, not speed. For EEGMamba, Integrated Gradients (IG) maps were almost unchanged by pruning (Pearson $r \geq 0.993$) and kept a posterior MDD-related pattern on both datasets.

Limitations and future work. (i) Both cohorts are resting-state, eyes-closed MDD-versus-healthy datasets (58 and 345 subjects) without cross-cohort evaluation; training on one cohort and testing on the other is the next step. (ii) No significance tests or repeated runs were performed, so method comparisons are descriptive; repeated runs with paired tests would show whether CSI's gains are reliable. (iii) Attribution agreement was partly enforced by design (cutoff selection and a saliency-alignment loss) and was not computed for magnitude- or random-pruned models; it is thus a consistency check, not independent validation. An ablation without the alignment loss, with the same analysis for the baselines, would show whether preservation is specific to CSI. IG maps also reflect model use, not physiology, so the posterior pattern should be checked against spectral measures such as alpha power. (iv) CSI summarizes each class by one centroid, so it may underestimate separability of heterogeneous classes such as MDD, uses hard labels, and was applied only to trailing blocks; we will evaluate the probabilistic form of CBPI, extend pruning to channels and widths, add quantization, and measure efficiency on clinical hardware.

## VI. CONCLUSION

This paper introduced Center-Based Predictive Information (CBPI) and used its hard-label form, CSI, to decide where to prune Mamba-based EEG classifiers for MDD detection. On two cohorts, CSI profiles saturated early in MambaVision-T, so the deeper blocks could be removed. This cut parameters by 65–76% and sped up inference by up to 2.1×, while subject-level AUC was preserved or higher. The already compact EEGMamba lost 8–24% of its parameters at essentially unchanged performance, and its Integrated Gradients maps remained highly similar after pruning, which serves as a consistency check. The benefit of CSI over magnitude-based and random pruning varied with dataset and backbone, with the clearest gains in accuracy at a given model size. Future work includes cross-cohort validation, repeated runs with statistical testing, an ablation of the saliency-alignment loss, the probabilistic form of CBPI, and joint channel pruning with quantization.

## Acknowledgment

This research is financially supported by "Shahid Beheshti University of Medical Sciences" (Grant No. 43022352).